\documentclass[11pt]{article}

\usepackage[T1]{fontenc}
\usepackage{times}                         %
\usepackage[scaled=0.92]{helvet}           %
\usepackage{courier}                       %

\usepackage[margin=1in, top=1in]{geometry}
\usepackage{fancyhdr}
\usepackage{titlesec}

\usepackage{xcolor}

\usepackage{graphicx}
\usepackage{amsmath}

\definecolor{qc_darkblue}{rgb}{0.008,0.063,0.247}
\definecolor{qc_blue}{rgb}{0.164,0.164,0.914}
\providecommand{\titlefont}{\sffamily\bfseries}

\titleformat{\section}{\sffamily\Large\bfseries\color{qc_darkblue}}{\thesection}{0.7em}{}
\titleformat{\subsection}{\sffamily\large\bfseries\color{qc_darkblue}}{\thesubsection}{0.6em}{}
\titlespacing*{\section}{0em}{1em}{.5em}
\titlespacing*{\subsection}{0em}{.7em}{.35em}

\usepackage[numbers,sort&compress]{natbib}

\usepackage[colorlinks=true,linkcolor=qc_blue,citecolor=qc_blue,urlcolor=qc_blue,
            breaklinks=true,bookmarks=false]{hyperref}

\usepackage{booktabs,array}
\usepackage[font=small,labelfont={bf,sf},labelsep=period]{caption}

\usepackage{enumitem}

\usepackage{fix-cm}
\usepackage{etoolbox}
\usepackage{url}
\usepackage{amssymb}
\usepackage{colortbl}

\usepackage{chancery}

\newcommand{\PaperWordmarkFont}{\fontfamily{pzc}\selectfont\itshape}
\definecolor{paperwordmarkblue}{RGB}{117,152,224}

\newcommand{\PaperTitleBrand}{Decompile to Learn}
\newcommand{\PaperTitleDescriptor}{%
Self-Improving 3D Agents via Skill Distillation from Long-Horizon Trajectories}
\newcommand{\PaperTitle}{\PaperTitleBrand: \PaperTitleDescriptor}

\newcommand{\PaperAuthorsPlain}{Mengqi Zhou, Youtian Lin, Yikang Yang, Zhanpeng Hu, Leyi Xu, Feihu Zhang, Xun Cao, Jiaheng Liu, Yao Yao}
\newcommand{\PaperAuthorBlock}{%
  {\centering
    \setlength{\parskip}{0pt}%
    \color{qc_blue}\sffamily\fontsize{10.5}{14.5}\selectfont
    Mengqi Zhou\textsuperscript{1,2},
    Youtian Lin\textsuperscript{1,2},
    Yikang Yang\textsuperscript{1,2},
    Zhanpeng Hu\textsuperscript{1,2}\\
    Leyi Xu\textsuperscript{1},
    Feihu Zhang\textsuperscript{2},
    Xun Cao\textsuperscript{1},
    Jiaheng Liu\textsuperscript{1},
    Yao Yao\textsuperscript{1,2}\\[3pt]
    {\normalfont\itshape\fontsize{9.5}{12}\selectfont
      \textsuperscript{1}Nanjing University\qquad
      \textsuperscript{2}Envision\par}%
  }%
}

\title{\PaperTitle}
\author{\PaperAuthorsPlain}
\hypersetup{pdftitle={\PaperTitle},pdfauthor={\PaperAuthorsPlain}}

\newcommand{\NJUResultsComparison}{%
  \begin{figure}[p]
  \renewenvironment{figure*}[1][]{%
    \begin{minipage}{\linewidth}\captionsetup{type=figure}%
  }{\end{minipage}}%
\begin{figure*}[!t]
  \centering
  \includegraphics[width=\textwidth]{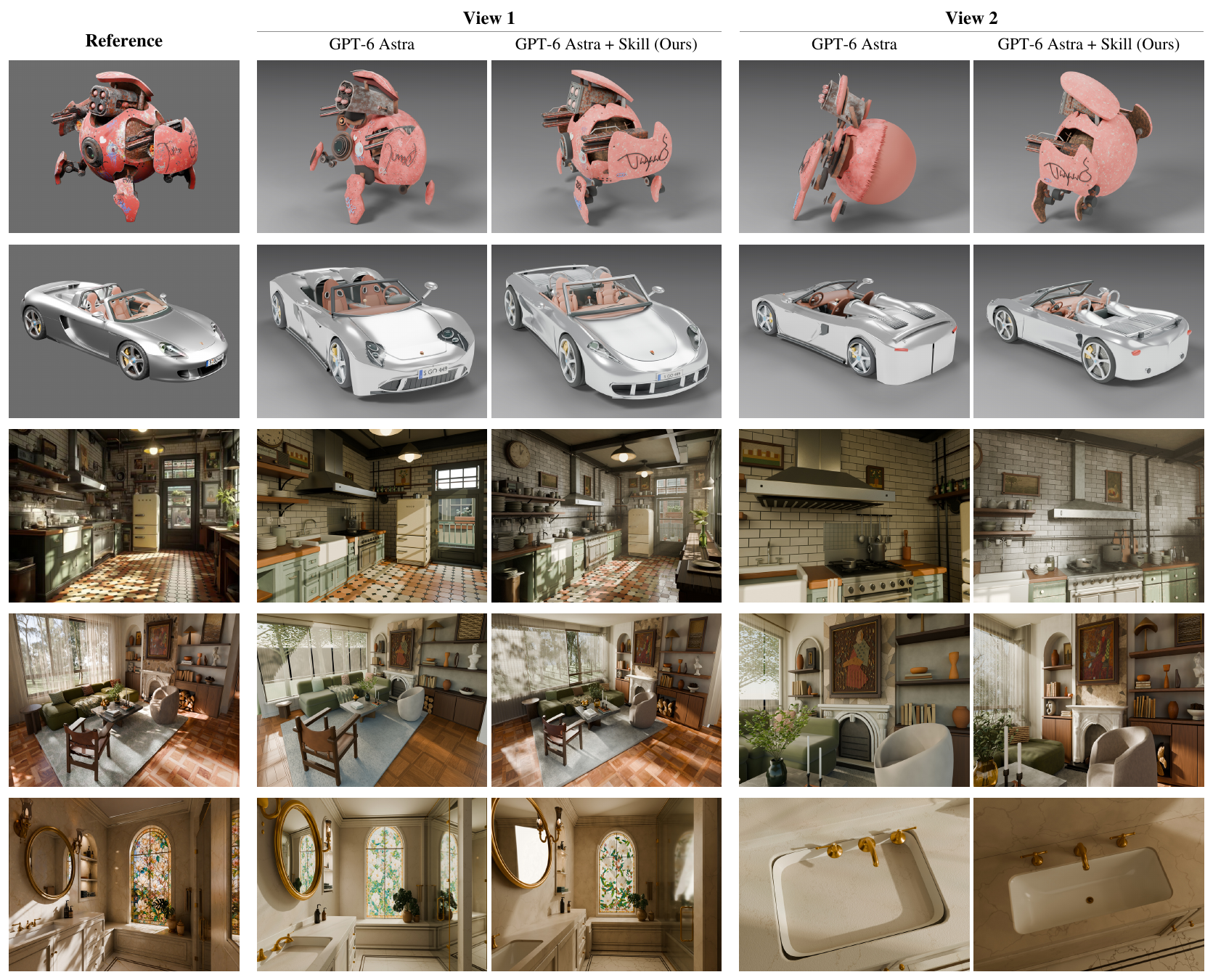}
  \captionsetup{skip=6pt}
  \caption{\textbf{Single-image 3D modeling with distilled skills, seen from two viewpoints.}
  Each row shows the reference image and two views of the models built by GPT-6 Astra.
  With the distilled skill, the robot’s side armor curves around its body, and the convertible has a better-proportioned body with a smoothly rounded rear.
  The kitchen has cookware and dishes arranged around the stove, with sunlight falling across the cabinets and patterned floor.
  In the living room, books and vases fill the shelves around the fireplace, while light from the window falls across the seating area.
  The second bathroom view shows a sink with a recessed basin and a visible drain.}
  \label{fig:skill-multiview}
  \vspace{-9pt}
\end{figure*}
  \par\vspace{20pt}%
  \renewenvironment{table}[1][]{%
    \begin{minipage}{\linewidth}\captionsetup{type=table}%
  }{\end{minipage}}%

\begin{table}[t]
  \centering
  \captionsetup{skip=6pt}
  \caption{\textbf{Effect of distilled skills on single-image 3D modeling.}
  $\Delta$Overall is the gain over each agent's no-skill baseline on the same 30 evaluation cases (Table~\ref{tab:reconstruction-results}(c) for GPT-6 Astra). The leave-one-case-out (LOO) range gives the smallest and largest gains after omitting each case in turn from both configurations.}
  \label{tab:skill-effect-common30}
  \begingroup
  \fontsize{8.3}{10.5}\selectfont
  \setlength{\tabcolsep}{1pt}
  \renewcommand{\arraystretch}{1.05}
  \begin{tabular*}{\SkillEffectTableWidth}{@{\extracolsep{\fill}}lrrrrr@{}}
    \toprule
    \textbf{Configuration} & \textbf{Match}$\uparrow$ & \textbf{Quality}$\uparrow$ & \textbf{Overall}$\uparrow$ & $\Delta$\textbf{Overall} & \textbf{LOO range} \\
    \midrule
    \rowcolor{black!7}\multicolumn{6}{c}{\textit{GPT-6 Astra} (Codex)} \\
    Without skill & 62.72 & 60.54 & 61.63 & --- & --- \\
    + Skill & \textbf{67.90} & \textbf{72.08} & \textbf{69.99} & \textbf{+8.36} & [+4.99, +9.70] \\
    \midrule
    \rowcolor{black!7}\multicolumn{6}{c}{\textit{DeepSeek V4.1 Flash} (DeepSeek Harness)} \\
    Without skill & 43.02 & 49.77 & 46.40 & --- & --- \\
    + Skill & \textbf{43.36} & \textbf{56.74} & \textbf{50.05} & \textbf{+3.65} & [+0.64, +6.87] \\
    \midrule
    \rowcolor{black!7}\multicolumn{6}{c}{\textit{Claude Opus 5.5} (Claude Code)} \\
    Without skill & 47.48 & 62.19 & 54.84 & --- & --- \\
    + Skill & \textbf{49.68} & \textbf{66.22} & \textbf{57.95} & \textbf{+3.11} & [+0.72, +4.88] \\
    \bottomrule
  \end{tabular*}
  \endgroup
\end{table}
  \end{figure}}
\newcommand{\SkillEffectTableWidth}{0.86\linewidth}
\newcommand{\NJUReconstructionRowStretch}{1.10}
\newcommand{\NJUReconstructionCaptionLayout}{\vspace*{8pt}\rightskip=0pt\relax\parfillskip=0pt plus 1fil\relax}

\newcommand{\NJUFitTableFont}[2]{%
  \ifstrequal{#1}{8.3}{\NJUOriginalFontsize{7.8}{9.2}}{\NJUOriginalFontsize{#1}{#2}}}
\AtBeginEnvironment{table*}{%
  \let\NJUOriginalFontsize\fontsize
  \let\fontsize\NJUFitTableFont}

\newcommand{\plate}[4]{%
  \par\medskip\noindent
  \begin{minipage}{\linewidth}
    \captionsetup{hypcap=true}\captionsetup{type=figure}%
    \centering\includegraphics[width=\linewidth,height=#2,keepaspectratio]{#1}\par
    \caption{#3}\label{#4}
  \end{minipage}\par}

\newlength{\NJUFooterRightEdge}
\newlength{\NJUNormalFootskip}
\fancypagestyle{balancedtitle}{%
  \fancyhf{}%
  \setlength{\headwidth}{\dimexpr\NJUFooterRightEdge-1in-\hoffset-\oddsidemargin\relax}%
  \fancyfoot[R]{\footnotesize\thepage}%
}

\begin{document}
\setlength{\NJUFooterRightEdge}{\dimexpr1in+\hoffset+\oddsidemargin+\textwidth\relax}
\setlength{\NJUNormalFootskip}{\footskip}
\newgeometry{left=1in,right=1in,top=0.55in,bottom=1in,footskip=\NJUNormalFootskip}
\thispagestyle{balancedtitle}
\begingroup
\setlength{\parskip}{0pt}
\noindent\includegraphics[width=2.8cm]{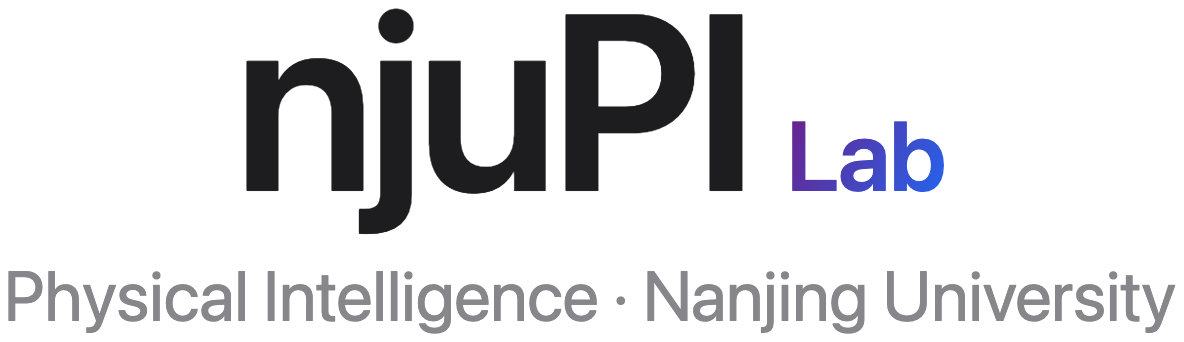}\par
\vspace{4pt}
{\centering\PaperWordmarkFont\fontsize{34}{38}\selectfont\color{paperwordmarkblue}\PaperTitleBrand\par}
\vspace{4pt}
{\centering\titlefont\fontsize{13.5}{16}\selectfont\color{qc_darkblue}\PaperTitleDescriptor\par}
\vspace{8pt}
\PaperAuthorBlock
\vspace{10pt}
\noindent\includegraphics[width=\linewidth]{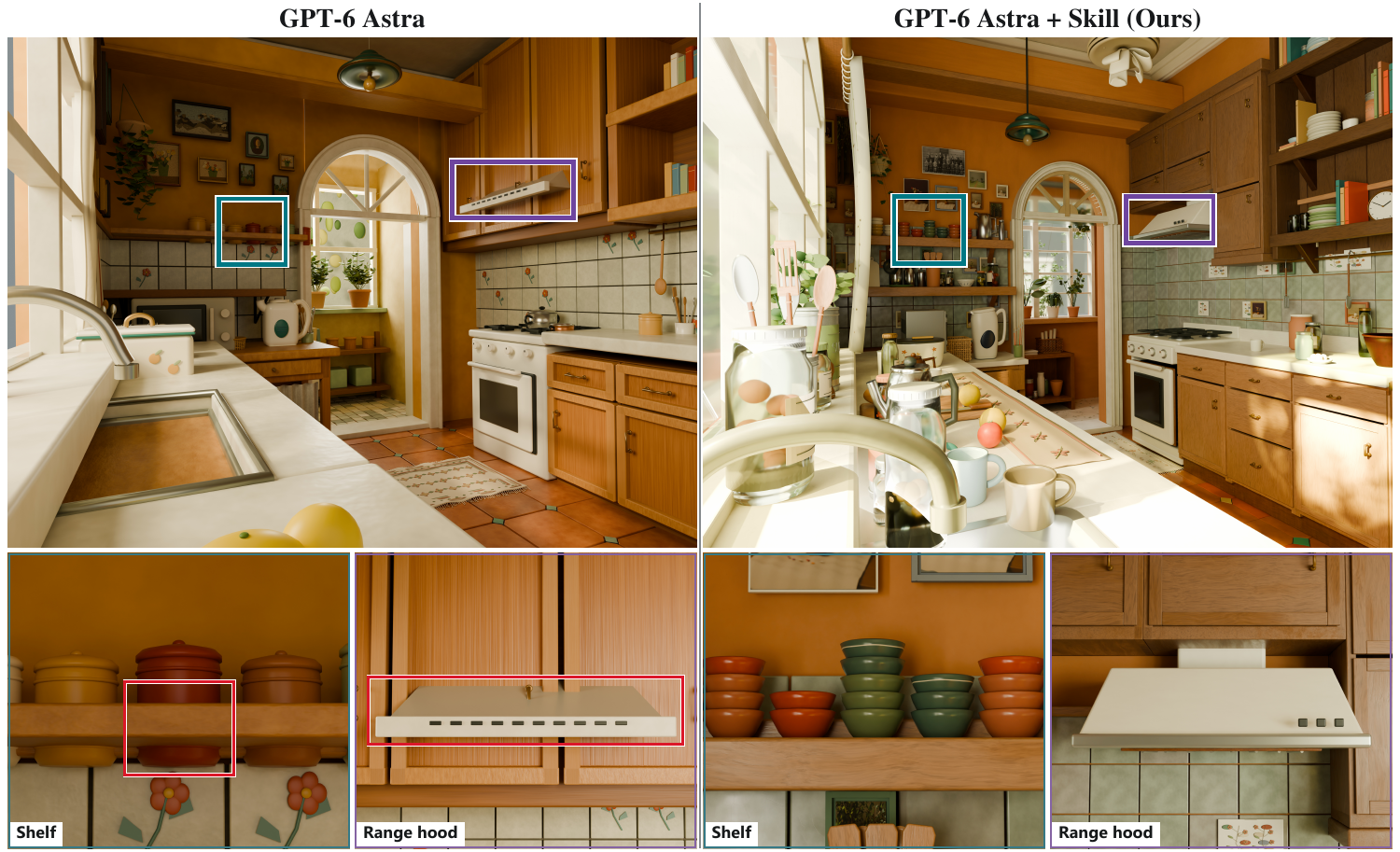}\par
\captionsetup{font={small},skip=6pt,justification=justified,singlelinecheck=false}
\captionof{figure}{\textbf{A distilled skill helps GPT-6 Astra model a more detailed kitchen with natural lighting and a coherent layout.}
    Decompile to Learn takes long-horizon 3D decompilation trajectories as input and distills them into a reusable modeling skill.
    Using Codex and Blender, GPT-6 Astra models the kitchen from the same reference image without the skill (left) and with it (right).
    In the right panel, cookware and tableware fill the shelves and counters, and daylight from the window casts shadows across the cabinetry.
    In the close-ups on the right, stacks of green and orange bowls rest on the wooden shelf, and the range hood fits beneath the wall cabinets in front of the tiled backsplash.}
\vspace{10pt}
{\fontsize{10.5}{13.0}\selectfont
\noindent%
We introduce Decompile to Learn, a framework for skill-level recursive self-improvement in agentic 3D modeling. Through long-horizon decompilation, a coding agent constructs an executable 3D program from an image, video, or existing 3D model, recording its edits, the feedback it receives, and the criteria it uses to verify the result. A distillation agent turns these trajectories into a reusable skill that specifies which modeling procedures to use, when to apply them, and how to check their outputs. In each round, fresh agents test candidate skill revisions on the same tasks. Blind rankings of the resulting models and feedback from execution guide the next revision without task-specific scoring functions or model weight updates. Given a user-defined goal, the agent refines the skill without further human feedback. On 30 single-image 3D modeling tasks, all three agents score higher in output quality and Overall with the distilled skill. GPT-6 Astra’s overall quality score rises from 61.63 to 69.99. In a GPT-6 Astra ablation, distilling from both decompilation trajectories and trial feedback yields an overall score 4.74 points higher than distilling from trial feedback alone.\space\space The project page is available at \url{https://spatiaos.github.io/projects/decompile-to-learn/}.\par}
\endgroup

\restoregeometry
\raggedbottom

\newcommand{\AgentArtistPipelineFigure}{%
  \begin{figure*}[!t]
    \centering
    \includegraphics[width=\textwidth]{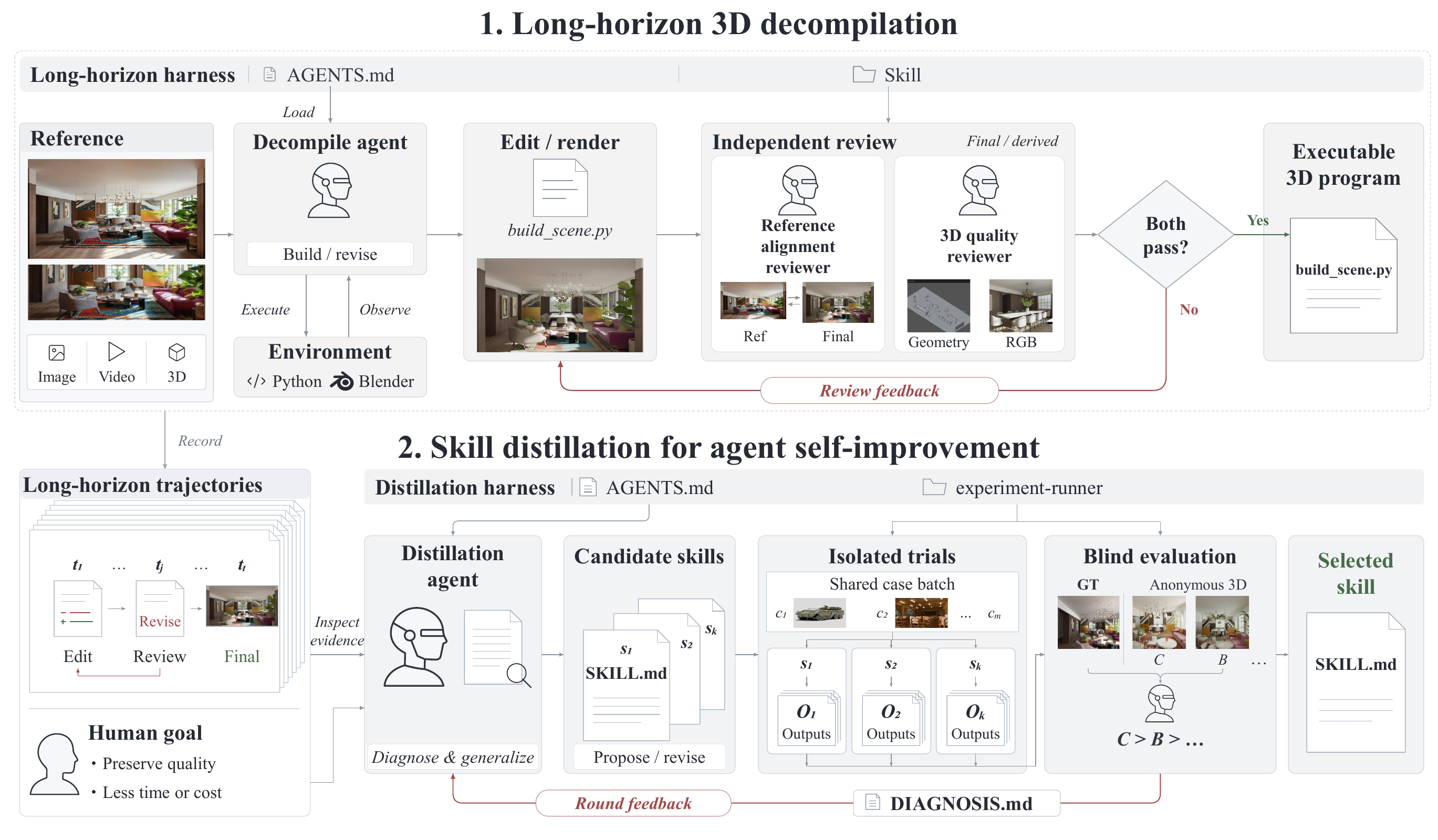}%
    \caption{\textbf{Overview of Decompile to Learn.}
    \textbf{(1) Long-horizon 3D decompilation.} Given an image, video, or 3D model as a reference, a decompilation agent builds an executable 3D program and revises it with feedback from two independent reviewers. One assesses fidelity to the reference and the other assesses 3D quality. We retain the final program and the trajectory of modeling decisions, feedback, and repairs.
    \textbf{(2) Skill distillation for agent self-improvement.} A distillation agent takes these trajectories and a user-specified goal as input and proposes candidate skills. The target agent tests each candidate on the same validation cases in isolated trials. An independent reviewer ranks the anonymized outputs. The distillation agent uses the rankings and execution feedback to refine candidates and select a reusable skill~$\mathcal S^\star$.}
    \label{fig:agent-artist-pipeline}
  \end{figure*}%
}

\section{Introduction}

Coding agents can build complex 3D objects and scenes by writing programs, inspecting the geometry and renderings they produce, and revising their work. When reconstructing from an image, a video, or an existing 3D asset, an agent can use the reference to judge whether a modeling decision brings its output closer to the target. Such feedback helps the agent improve the model at hand. Improving how it models the next object or scene, however, requires identifying which lessons from the current task will transfer. We study how agents can distill reusable skills from long-horizon modeling trajectories and refine those skills by testing them on subsequent tasks.

\par\addvspace{5.0pt}
Prior work has explored several ways to improve agents' 3D modeling capabilities.
Modeling programs express Boolean constructions~\citep{sharma2018csgnet,nandi2020szalinski},
part assemblies~\citep{jones2020shapeassembly}, and rules for generating
scenes~\citep{raistrick2023infinigen,sun2023threedgpt}. CAD methods generate
operation sequences~\citep{wu2021deepcad} or recover extrusion parameters and
modeling code from point clouds~\citep{uy2022point2cyl,rukhovich2025cadrecode}.
Executing inferred shape programs can provide training examples~\citep{jones2022plad},
and rewriting them can improve geometric fit~\citep{ganeshan2023siri}.

\par\addvspace{5.0pt}
Scene modeling agents use self-evaluation or visual feedback to guide
revisions~\citep{yang2025sceneweaver,luo2026sceneassistant}.
VIGA~\citep{yin2026viga} uses rendered views and their source
code to guide subsequent edits. Agents also reuse modeling code.
SceneCraft~\citep{hu2024scenecraft} collects frequently used Blender functions
in a library, while BlenderRAG~\citep{rondelli2026blenderrag} retrieves
expert-validated examples for similar objects. Agents can learn from prior
attempts by retaining reflections~\citep{shinn2023reflexion}, extracting
strategies~\citep{zhao2024expel,ouyang2026reasoningbank}, or inducing reusable
workflows~\citep{wang2025awm}. Resource2Skill~\citep{fan2026resource2skill}
extracts procedures from resources such as tutorials, and EvoSkill~\citep{alzubi2026evoskill}
selects skill revisions using scores on labeled validation tasks. In Blender,
cc-blender-skill~\citep{roble2026ccblenderskill,roble2026testerpatcher} automates
recipe testing and repair while leaving aesthetic judgments to the user.

\par\addvspace{5.0pt}
Existing approaches face three challenges in agent self-improvement. First,
methods that acquire skills from libraries or tutorials are limited by what
those resources cover. For unfamiliar targets, they may offer little
guidance on key modeling operations. Second,
benchmark-driven methods rely on task-specific scoring rules to determine
which skill revisions to retain. Third, human-in-the-loop methods depend on
users to identify shortcomings and provide feedback for the next revision. We
therefore seek a general approach to self-improvement that enables 3D
modeling agents to (1) improve their modeling capabilities through their own
experience across tasks without relying on an external knowledge base or
tutorials, (2) assess their progress without requiring task-specific scoring
metrics, and (3) refine their skills toward a user-defined goal without further human feedback.

\par\addvspace{5.0pt}
We introduce \emph{Decompile to Learn}
(Figure~\ref{fig:agent-artist-pipeline}), a two-stage framework that combines
long-horizon 3D decompilation with self-improved skill distillation. In the first stage, a decompilation agent writes, executes, and
revises a 3D program to reproduce a reference under independent review. This
process yields an executable program and an execution trajectory recording
construction decisions, feedback, and repairs. In the second stage, a skill
distillation agent analyzes these trajectories and proposes candidate skills,
which a target agent tries out on validation cases. An independent
reviewer agent ranks the resulting reconstructions by their fidelity to the
reference. The distillation agent uses these rankings and execution feedback
to refine the skills for later modeling tasks
without updating the target agent's weights.

\par\addvspace{5.0pt}
On 30 single-image 3D modeling cases, all three agents score higher in output quality and Overall with the distilled skill. Their overall scores exceed their no-skill baselines by 3.11 to 8.36 points.
The larger gains in output quality are particularly relevant when a single view leaves the underlying geometry ambiguous.
For example, two models may place a bathroom sink beneath the faucet in the reference view, yet a closer view reveals whether the basin forms a continuous, recessed surface (Fig.~\ref{fig:skill-multiview}, bottom row).
Our qualitative results show that the distilled skill helps the agent resolve such details and build more richly furnished and coherently lit interiors.

\par\addvspace{5.0pt}
We also examine where this guidance comes from.
When both skill variants receive feedback from candidate trials, including long-horizon 3D decompilation trajectories during distillation raises GPT-6 Astra’s overall score from 65.25 to 69.99.
These trajectories record intermediate modeling decisions, failed attempts, and repairs.
The gain suggests that decisions and repairs from earlier models can guide subsequent 3D modeling tasks.
Our contributions follow.
\begingroup
\setlength{\leftmargini}{2em}
\begin{itemize}[topsep=5.0pt, itemsep=2.5pt]
  \item \textbf{Decompile to Learn.}
  Our framework lets agents learn reusable 3D modeling skills from images, videos, and 3D models, even when modeling instructions are unavailable.
  Long-horizon 3D decompilation trajectories capture the modeling experience that agents can reuse on new tasks.
  \item \textbf{Self-improved skill distillation.}
  Given a user-defined goal, the agent selected skill revisions using blind rankings of validation outputs and execution feedback, without human ratings or a task-specific scoring function.
  \item \textbf{Comprehensive evaluation.}
  On these 30 cases, all three agents score higher in output quality and Overall with the distilled skill.
  We also compare modeling quality and execution cost across reference modalities, modeling tools, base models, and agent harnesses.
  Ablations with GPT-6 Astra show that adding long-horizon 3D decompilation trajectories during distillation improves on trial feedback alone.
\end{itemize}
\endgroup

  \AgentArtistPipelineFigure

\section{Related Work}

\paragraph{Feedback Loops for 3D Modeling Agents.}
A 3D modeling agent can refine a program in stages by inspecting what it produces
and revising the construction steps~\citep{he2026thinkingblender}. Geometric checks
can expose errors in generated CAD models~\citep{alrashedy2024cadcodeverify,barkley2026cadsmith}.
Procedura checks the assembly before visual refinement~\citep{lin2026procedura},
while img2cad combines geometric checks with visual comparisons against the input
image~\citep{yuitien2026img2cad}. Agents also differ in how they use this feedback
to choose the next edit. LL3M uses critic and verification agents to guide
revisions~\citep{lu2025ll3m}, and VIGA uses the history of code edits and renders
to guide subsequent changes~\citep{yin2026viga}. In our framework, two independent
reviewers assess how closely the reconstruction matches the reference and the
quality of its 3D construction. Their feedback guides the decompilation agent's
next edit, and the resulting trajectory provides the basis for skill distillation.

\begingroup
\makeatletter
\renewcommand{\paragraph}{\@startsection{paragraph}{4}{\z@}{6.5pt}{-1em}{\normalfont\normalsize\bfseries}}
\makeatother
\setlength{\parskip}{0pt}
\paragraph{Retrieval-Augmented 3D Modeling.}
BlenderRAG retrieves descriptions and Blender programs to guide code generation
\citep{rondelli2026blenderrag}, while Seek-CAD retrieves text--code pairs for parametric CAD
generation and refines its outputs using visual feedback \citep{li2025seekcad}. CAD-RAG
retrieves multimodal evidence for editable CAD models \citep{ananthakrishnan2025cadrag}, and
Holodeck retrieves assets for scene composition \citep{yang2023holodeck}. Indoor scene
models match furniture to a predicted layout by class and size \citep{paschalidou2021atiss}
or retrieve shapes using learned object features \citep{tang2024diffuscene}. The library determines which code and assets are available for reuse. Decompile to Learn uses reference images, videos, and 3D models to infer executable
construction programs and tests their outputs against the corresponding observations. It
distills the resulting \emph{agentic decompilation trajectories} into reusable skills that
specify how to perform a construction procedure, when it applies, and how to check its result.

\paragraph{\mbox{Agent Self-Improvement.}}
Resource2Skill distills re\-us\-able skills from tutorials and code repositories
\citep{fan2026resource2skill}, and SkillFoundry turns scientific code and documentation
into executable skills \citep{shen2026skillfoundry}. Skill-3D learns tool-use routines by solving spatial
reasoning tasks drawn from benchmarks \citep{li2026skill3d}. Methods that refine skills through practice differ in how they evaluate each attempt. Trace2Skill
uses correctness labels to separate successful and failed trajectories \citep{ni2026trace2skill},
and EvoSkill selects revisions by scoring answers on a labeled validation set
\citep{alzubi2026evoskill}. In Blender, cc-blender-skill automates recipe testing and repair,
leaving users to judge aesthetic quality \citep{roble2026ccblenderskill,roble2026testerpatcher}.

\par\endgroup

\par\addvspace{6.5pt}
Given reference observations and a user-specified objective, Decompile to Learn runs the
improvement loop autonomously. Its agents distill candidate construction and checking skills from
their own \emph{long-horizon 3D decompilation trajectories} and test them in fresh target-agent
runs. An independent reviewer ranks these models by reference fidelity. The distillation agent uses
the rankings and execution feedback to select and refine skills without benchmark-specific scores
or human feedback on individual runs.

\section{Method}

\subsection{Problem Formulation}
\begingroup
\makeatletter
\renewcommand{\paragraph}{\@startsection{paragraph}{4}{\z@}{6.5pt}{-1em}{\normalfont\normalsize\bfseries}}
\makeatother

Our goal is to improve a target agent's reconstruction capabilities by
distilling reusable skills from long-horizon agent execution trajectories.
Given $N$ reference observations, we first generate executable 3D programs
and their execution trajectories. We use these trajectories to propose candidate
skills and assess their effect by comparing reconstructions produced by the
same target agent with and without each skill. A user-specified objective $g$ guides skill
acquisition.

\paragraph{Decompilation.}
For each reference $r_i$ ($i=1,\dots,N$), the decompilation agent runs within
the fixed decompilation harness $H$ described in Section~\ref{sec:agent-loop} to produce a 3D program
$\hat p_i$ and a long-horizon execution trajectory $\tau_i$:
\begin{equation}
  (\hat p_i,\tau_i)=\operatorname{Decompile}_H(r_i).
\end{equation}
Let $\mathcal I_{\mathrm{acc}}\subseteq\{1,\dots,N\}$ denote the indices of accepted
runs, whose final programs pass both reference-alignment and 3D-quality reviews
and can be rebuilt from source alone in an empty workspace. We collect their
execution trajectories into the evidence set
$\mathcal T=\{\tau_i\mid i\in\mathcal I_{\mathrm{acc}}\}$.
Each retained trajectory records construction steps, checks, diagnoses, and
repairs, including failed attempts within the accepted run.

\paragraph{Distillation.}
Using $\mathcal T$ and objective $g$, the distillation agent iteratively
proposes candidate skills and refines them using execution feedback.
Let $\mathcal C$ collect the candidate skills evaluated throughout this
process:
\begin{equation}
  \mathcal C=\{\mathcal S_1,\dots,\mathcal S_K\}
  =\operatorname{Distill}(\mathcal T,g).
\end{equation}
Each candidate targets one mechanism in the construction process.
For a validation reference $r$ and a candidate $\mathcal S\in\mathcal C$,
the target agent $\mathcal A_{\mathrm{tgt}}$ generates a program, whose
execution produces the reconstruction:
\begin{equation}
  p_r(\mathcal S)=\mathcal A_{\mathrm{tgt}}(r;\mathcal S),\qquad
  \hat y_r(\mathcal S)=\operatorname{Run}\!\left(p_r(\mathcal S)\right).
\end{equation}
The same equations with $\mathcal S=\varnothing$ define the baseline without
an acquired skill. Holding the target agent, tools, and validation
references fixed, we compare candidate reconstructions with this baseline
and the long-horizon reconstructions. Let $\mathcal E$ denote the resulting
comparative evaluation evidence. This feedback guides subsequent proposals
and revisions; the accepted skill is retained when a revision offers no
improvement. After this iterative search, the selected skill is
\begin{equation}
  \mathcal S^\star=\operatorname{Select}\!\left(\mathcal C;\mathcal E,g\right).
\end{equation}
Sections~\ref{sec:agent-loop} and~\ref{sec:skill-distillation} describe the two stages in turn.

\par\endgroup

\subsection{Agentic Decompilation}
\label{sec:agent-loop}

\begingroup
\makeatletter
\renewcommand{\paragraph}{\@startsection{paragraph}{4}{\z@}{6.5pt}{-1em}{\normalfont\normalsize\bfseries}}
\makeatother
\paragraph{Decompiling a physical observation.}
Given images, a video, or a read-only 3D model, the agent infers an executable program that
reproduces the observed appearance, geometry, or motion. Multiple programs can explain the same
observations, so the agent need not recover the original construction program. The model must be
reproducible from source alone in an empty workspace. Its parts, relations, materials, and any
dynamics must be open to inspection.

\paragraph{Decompilation harness.}
The fixed harness $H$ comprises an \texttt{AGENTS.md} contract, a predefined harness skill, and a
Python and Blender environment. The contract limits references to inspection and requires the agent
to build the model from its own code. The skill specifies the edit--render--inspect--revise loop.
Two fresh reviewers assess the same model. The reference-alignment reviewer judges fidelity to the
reference, and the 3D-quality reviewer assesses construction quality. Their feedback guides
revisions, and both must approve the same version for a run to be accepted.

\paragraph{Long-horizon trajectories.}
For each accepted run, we retain the final program and its long-horizon execution trajectory. The
trajectory records intermediate program states, tool calls, renders, measurements, agent-written
checks, diagnoses, and review feedback, including failed attempts and subsequent repairs. These
records show the distillation agent how the modeling agent identified and repaired errors even when
the reference provided no construction instructions.

\clearpage
\begin{figure}[p]
  \centering
  \small
  \sloppy
  \setlength{\parskip}{0pt}
  \captionsetup{hypcap=false,justification=justified,singlelinecheck=false,skip=6pt}
  \includegraphics[width=\linewidth,height=0.95\textheight,keepaspectratio]{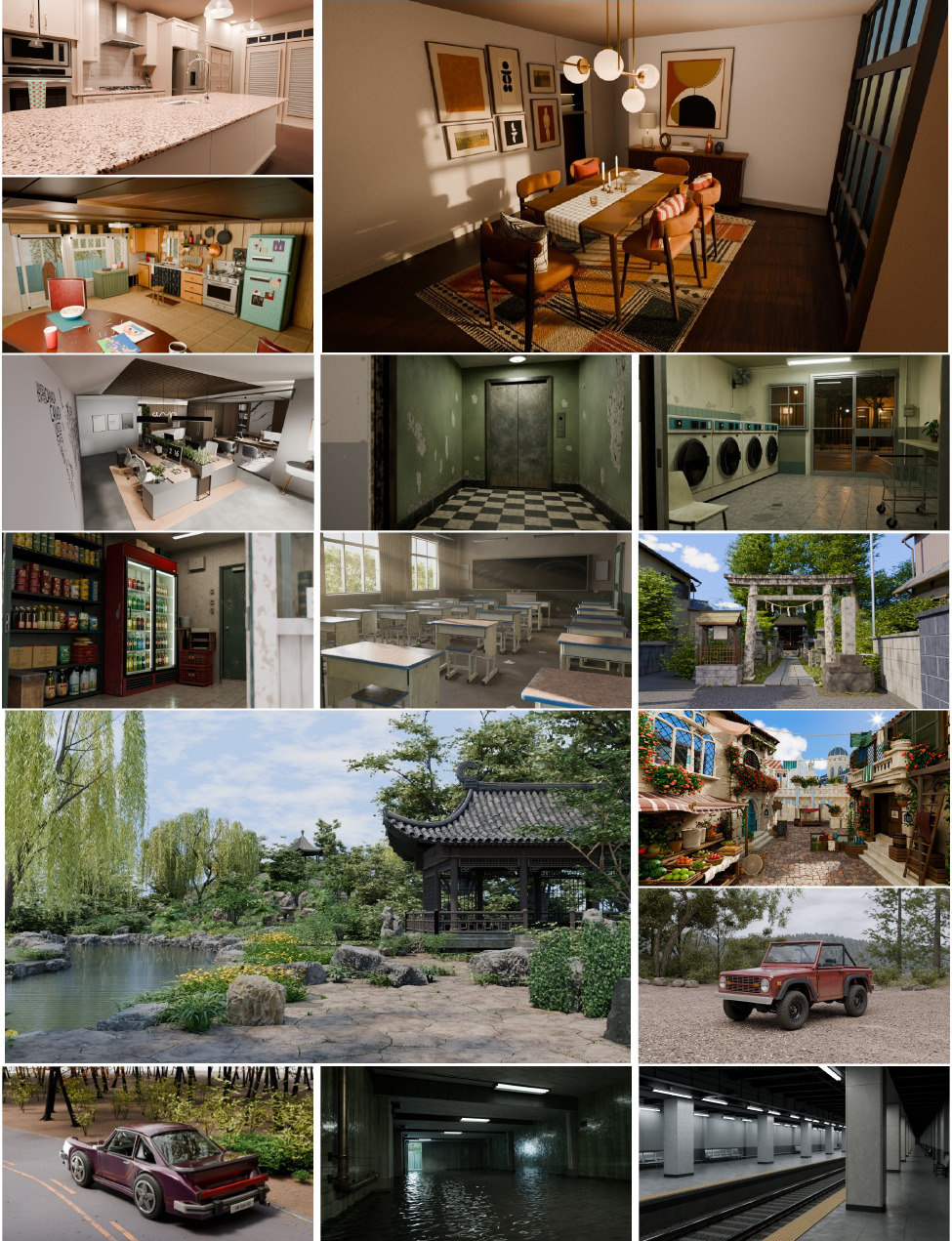}
  \caption{\textbf{Scene modeling showcase.} These 15 renders come from five single-image and ten video-conditioned modeling runs. They span furnished interiors, gardens, streets, and transit spaces.}
  \label{fig:scenes}
\end{figure}

\begin{figure}[p]
  \centering
  \small
  \sloppy
  \setlength{\parskip}{0pt}
  \captionsetup{hypcap=false,justification=justified,singlelinecheck=false,skip=6pt}
  \includegraphics[width=\linewidth,height=0.95\textheight,keepaspectratio]{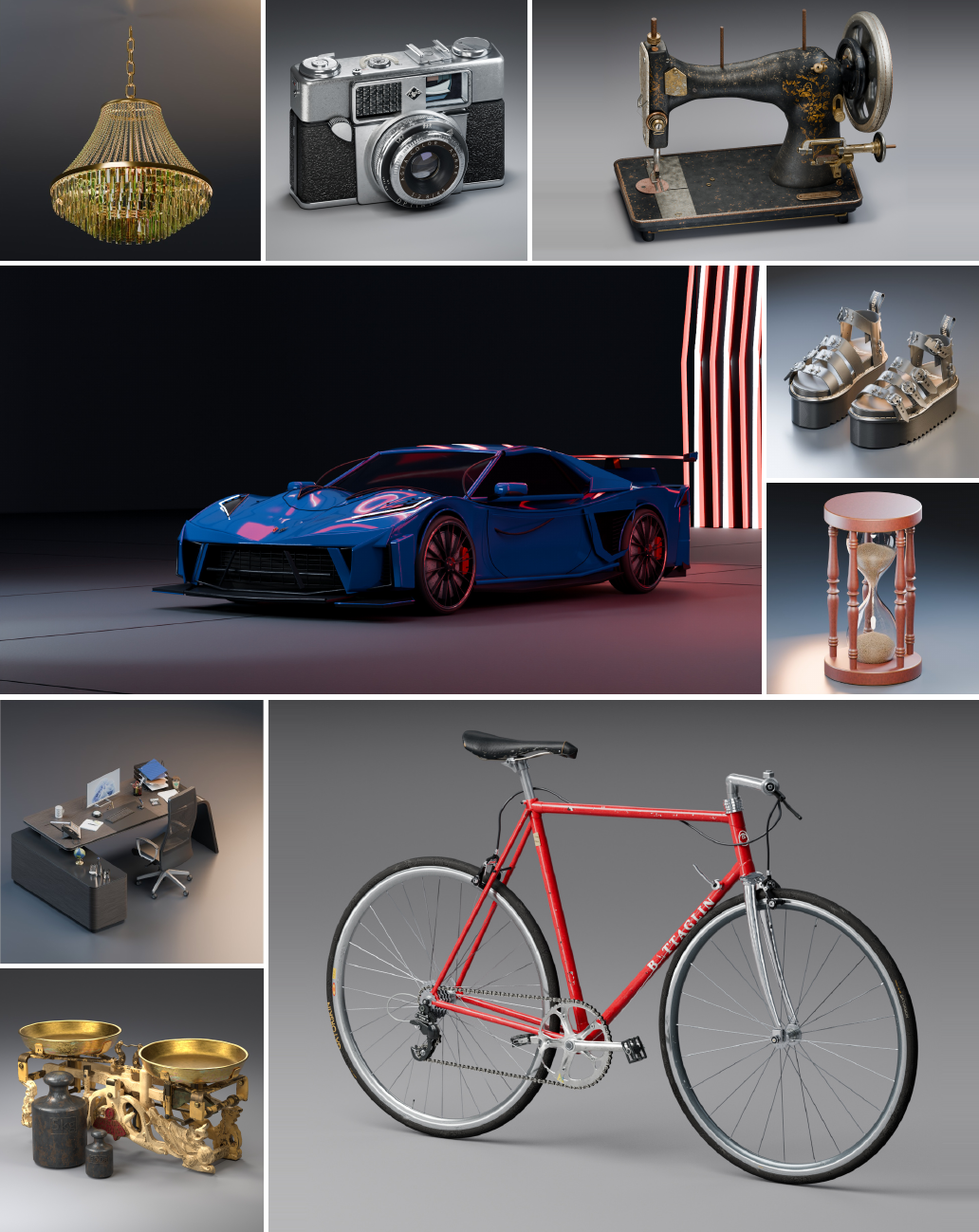}
  \caption{\textbf{Object modeling showcase.} The camera, bicycle, sewing machine, and balance were modeled from images, the sports car from video, and the other four objects from native 3D assets.}
  \label{fig:objects}
\end{figure}

\begin{figure}[p]
  \centering
  \small
  \sloppy
  \setlength{\parskip}{0pt}
  \captionsetup{hypcap=false,justification=justified,singlelinecheck=false,skip=6pt}
  \includegraphics[width=\linewidth,height=0.95\textheight,keepaspectratio]{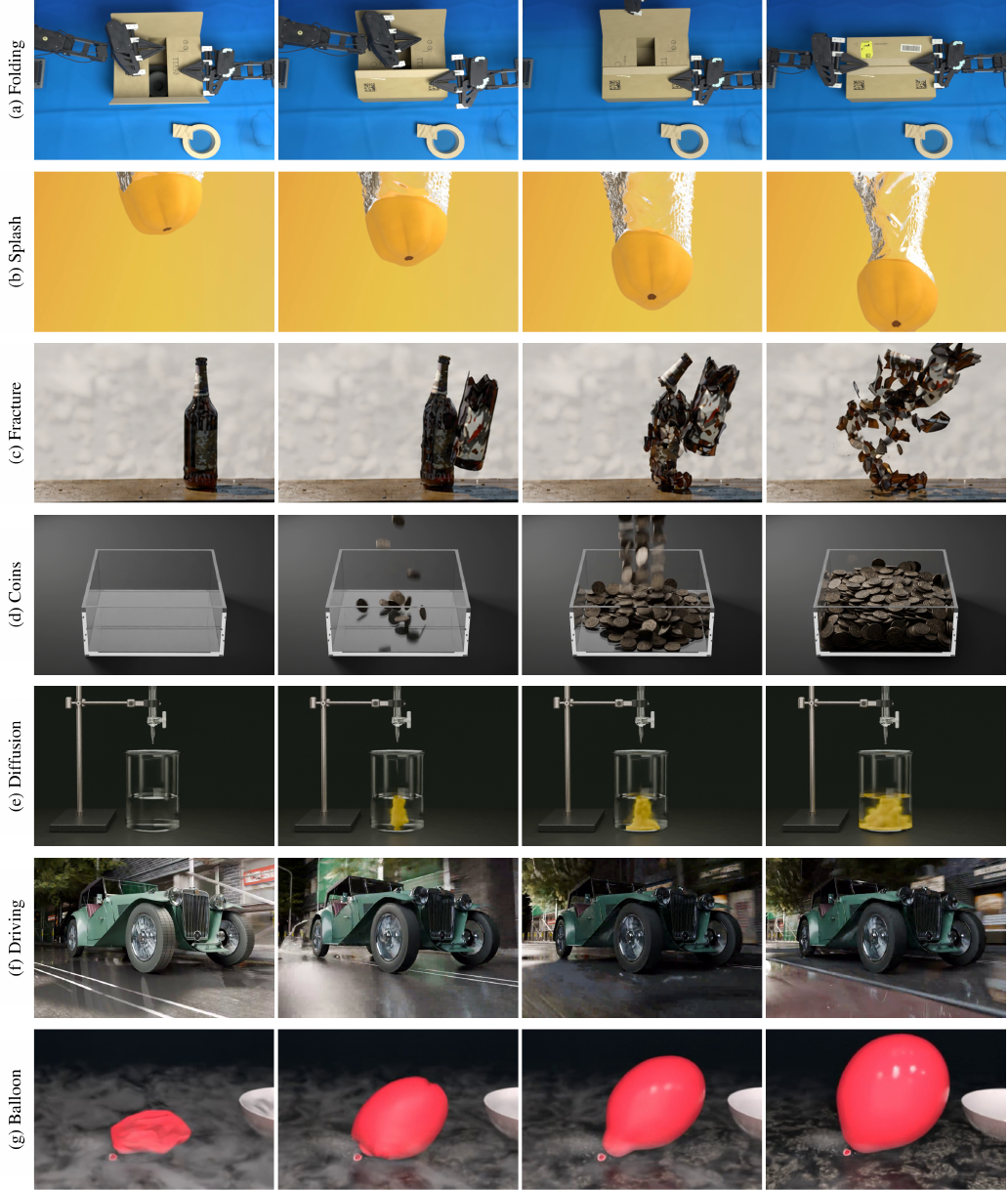}
  \caption{\textbf{Dynamic showcase examples.} Four frames per row show (a) robotic box folding, (b) fruit entering water, (c) a bottle fracturing after collision, (d) falling coins accumulating in a container, (e) yellow dye dispersing in liquid, (f) a car driving along a wet street, and (g) a balloon recovering its volume. Frames are sampled in temporal order within each sequence. The modeled sequences capture changes in shape over time, from the bottle breaking apart on impact to the flattened balloon regaining its rounded shape.}
  \label{fig:motion}
\end{figure}

\clearpage
\paragraph{Decompilation examples.}
The programs produced by this stage cover scenes, individual objects, and dynamic
sequences. Figure~\ref{fig:scenes} illustrates spatial layouts and lighting across
indoor and outdoor environments. Figure~\ref{fig:objects} shows objects built from
parts at different scales, including the bicycle's hub, spokes, and rim.
Figure~\ref{fig:motion} shows changes in pose and shape over time, including
coordinated motion of the grippers and cardboard flaps during box folding.
\par

\par\endgroup

\subsection{Skill Distillation}
\label{sec:skill-distillation}

\paragraph{Distillation harness.}
The distillation agent starts from the trajectory set $\mathcal T$ and a
user-specified objective $g$, and incorporates execution and evaluation feedback
from earlier rounds. An \texttt{AGENTS.md} contract specifies evidence access,
candidate granularity, and evaluation rules. An experiment runner orchestrates
target-agent runs, freezes their outputs, and coordinates evaluation. Within these
constraints, the distillation agent chooses which experiences to analyze and which
construction mechanisms to improve. Candidates are packaged as skill files for the
target agent.

\begingroup
\makeatletter
\renewcommand{\paragraph}{\@startsection{paragraph}{4}{\z@}{6.5pt}{-1em}{\normalfont\normalsize\bfseries}}
\makeatother
\setlength{\parskip}{0pt}
\paragraph{Candidate skills from trajectories.}
The distillation agent analyzes construction decisions, execution feedback,
failures, and repairs to propose reusable construction or checking procedures.
Each candidate targets one mechanism and states its expected benefit under $g$.
In each round, the target agent tests three candidate skills on the same validation cases, using the same tools. The target agent receives the candidate skill
and task input, without access to the source trajectories or distillation records.
Evaluation feedback informs the next round of proposals and revisions.

\paragraph{Blind evaluation and selection.}
For each case, a fresh, independent reviewer agent receives the reference and anonymized
reconstruction artifacts, without pre-rendered panels or reports. It renders its
own views and ranks the reconstructions by fidelity to the reference. Candidate
identities are revealed only after all rankings are complete. The distillation
agent uses these rankings and execution feedback to compare candidates with the
baseline without an acquired skill and the long-horizon reconstructions, and to
select skills according to $g$. A revision replaces the current skill only if it better meets $g$. The agent uses this feedback to
refine the retained skill or propose a new candidate in the next round.
\par\endgroup

\begingroup
\section{Experiments}

We ask three questions. First, does a distilled skill improve reference fidelity and output quality
in single-image 3D modeling? Second, how do modeling quality and execution cost vary with reference
modality, modeling tool, base model, and agent harness? Third, how do independent reviews affect
long-horizon 3D decompilation, and how do long-horizon 3D decompilation trajectories contribute to
skill distillation?

\NJUResultsComparison

\subsection{Experimental setup}

\paragraph{Data for skill distillation and evaluation.}
We use seven BlenderKit assets~\citep{blendkitsource} for training and three for validation.
All experiments share 30 evaluation cases disjoint from these ten assets, spanning household objects, vehicles, characters, buildings, and furnished interiors. The distillation agent
derives candidate skills from long-horizon 3D decompilation trajectories on
the seven training cases. It then refines them using execution feedback from trials on
the validation cases.

For each evaluation case, we render a single image, a set of views, and a video from the same asset. The original asset serves as the native 3D reference.

\begingroup
\makeatletter
\renewcommand{\paragraph}{\@startsection{paragraph}{4}{\z@}{6.5pt}{-1em}{\normalfont\normalsize\bfseries}}
\makeatother
\setlength{\parskip}{0pt}
\paragraph{Evaluation metrics.}
Match measures fidelity to the reference in appearance and geometry. We assess appearance with
MS-SSIM~\citep{wang2003msssim}, LPIPS~\citep{zhang2018lpips}, and a GPT rating of visual agreement
(GPT-M), and geometry with Chamfer distance~\citep{mescheder2019occupancy} and surface
F-score~\citep{tatarchenko2019singleview}. Quality combines three measures of render quality
(MUSIQ~\citep{ke2021musiq}, NIMA~\citep{talebi2018nima}, and a GPT rating, GPT-R) with the invalid
interior-edge rate (IE), a measure of geometric validity. For each configuration in
Tables~\ref{tab:skill-effect-common30}--\ref{tab:decompilation-ablations}, we average each raw
metric over evaluation cases with valid values for every component of its score, weighting those cases
equally. We then normalize these means using fixed ranges shared across configurations. We average five normalized components for Match and four for Quality. Overall is the mean of these two scores.

\paragraph{Baselines.}
We set a 10-hour time limit for every task across all experiments.
In Table~\ref{tab:skill-effect-common30}, we test all three agents with and without one shared distilled skill on the same 30 cases, fixing reference images, tool, and harness per agent. 
Starting from single-image modeling with GPT-6 Astra, Codex, and Blender, we vary the
reference modality, modeling tool, base model, or harness. We also evaluate VIGA, Resource2Skill, img2cad, and
Claude Fable 5.2 on single-image tasks in their supported configurations. For the same seven
training cases, we distill our skill from long-horizon 3D decompilation trajectories,
while Resource2Skill uses reference images.
\par\endgroup

\endgroup

\setlength{\textfloatsep}{11pt plus 1pt minus 1pt}
\setlength{\dbltextfloatsep}{11pt plus 1pt minus 1pt}
\setlength{\dblfloatsep}{7pt plus 1pt minus 1pt}

\begin{table*}[!t]
\par
\noindent\begin{minipage}{\linewidth}
  \refstepcounter{table}\label{tab:reconstruction-results}
  {\small\raggedright\NJUReconstructionCaptionLayout\textbf{Table \thetable. Reference fidelity, output quality, and cost of 3D modeling on 30 evaluation cases.}
Overall is the equally weighted average of Match and Quality.
Match measures how closely the model reproduces the reference in appearance and 3D geometry.
Quality assesses the visual quality of the rendered views and the geometric validity of the model.
Panels (a)--(d) compare reference modalities, modeling tools, base models, and agent harnesses, respectively.
Their shared baseline uses GPT-6 Astra with Codex and Blender to model each target from a single image.
Panel (e) compares our method with four single-image baselines. VIGA, Resource2Skill, and img2cad use GPT-6 Astra as their base model.
Claude Fable 5.2 runs in Claude Code, and GPT-6 Astra + Skill (Ours) runs in Codex.\par}
  \vspace{5pt}
  \begingroup
  \centering
  \fontsize{8}{9.6}\selectfont
  \definecolor{ReconImage}{rgb}{0.95,0.92,0.87}
  \definecolor{ReconCost}{rgb}{0.93,0.91,0.97}
  \definecolor{ReconVideo}{rgb}{0.88,0.92,0.89}
  \definecolor{ReconAsset}{rgb}{0.88,0.92,0.96}
  \setlength{\tabcolsep}{2pt}
  
    \renewcommand{\arraystretch}{\NJUReconstructionRowStretch}
  
  \setlength{\aboverulesep}{0.79pt}\setlength{\belowrulesep}{0.79pt}
  \newlength{\ReconLabelWidth}
  \newlength{\ReconNumberWidth}
  \setlength{\ReconLabelWidth}{87.5pt}
  \setlength{\ReconNumberWidth}{\dimexpr(\linewidth-\ReconLabelWidth-20\tabcolsep-23pt)/14\relax}
  \newcolumntype{N}{>{\centering\arraybackslash}p{\ReconNumberWidth}}
  \newcommand{\ReconMetric}[2]{\makebox[\ReconNumberWidth][c]{{\fontsize{6.8}{8}\selectfont\shortstack[c]{\strut#1\\\strut#2}}}}
  \newcommand{\ReconBest}[1]{{\bfseries#1}}
  \newcommand{\ReconBlock}[2]{\multicolumn{15}{c}{\textit{#1}\enspace{\fontsize{7.3}{8.7}\selectfont(using #2)}}}
  \begin{tabular}{@{}>{\raggedright\arraybackslash}p{\ReconLabelWidth}@{\hspace{2pt}}N@{\hspace{7pt}}*{2}{N}@{\hspace{7pt}}*{6}{N}@{\hspace{7pt}}*{5}{N}@{}}
    \toprule
    \multicolumn{1}{c}{\raisebox{-9pt}[0pt][0pt]{\textbf{Config.}}}
      & \multicolumn{1}{c}{\cellcolor{ReconImage}\textbf{Overall}}
      & \multicolumn{2}{c}{\cellcolor{ReconCost}\textbf{Cost}}
      & \multicolumn{6}{c}{\cellcolor{ReconVideo}\textbf{Reference match}}
      & \multicolumn{5}{c}{\cellcolor{ReconAsset}\textbf{Output quality}} \\
    \cmidrule(lr){2-2}\cmidrule(lr){3-4}\cmidrule(lr){5-10}\cmidrule(l){11-15}
    & \ReconMetric{Score}{$\uparrow$}
      & \ReconMetric{Tokens}{(M)} & \ReconMetric{Time}{(min)}
      & \ReconMetric{\textbf{Match}}{$\uparrow$}
      & \ReconMetric{MS-SSIM}{score $\uparrow$} & \ReconMetric{LPIPS}{score $\uparrow$}
      & \ReconMetric{GPT-M}{score $\uparrow$} & \ReconMetric{CD}{score $\uparrow$}
      & \ReconMetric{F$_1$ @ 1\%}{score $\uparrow$}
      & \ReconMetric{\textbf{Quality}}{$\uparrow$}
      & \ReconMetric{MUSIQ}{score $\uparrow$} & \ReconMetric{NIMA}{score $\uparrow$}
      & \ReconMetric{GPT-R}{score $\uparrow$} & \ReconMetric{IE}{score $\uparrow$} \\
    \midrule
    \ReconBlock{(a) Reference input modality}{GPT-6 Astra, Blender, Codex} \\
    \midrule
Multi-view & 54.91 & 5.18 & 60.0 & 44.48 & 0.83 & 0.00 & 71.33 & 78.32 & 71.92 & 65.34 & 41.59 & 77.38 & 58.00 & 84.38 \\
Native 3D & \ReconBest{67.16} & 5.56 & 26.9 & 50.26 & 0.00 & 5.73 & 71.07 & 88.29 & 86.20 & 84.05 & 92.03 & 83.05 & 77.44 & 83.69 \\
Video & 49.81 & 6.75 & 41.5 & 48.33 & 22.15 & 22.39 & 62.07 & 69.74 & 65.29 & 51.29 & 30.42 & 63.60 & 48.00 & 63.13 \\
Single image & 61.63 & 3.82 & 25.0 & 62.72 & 68.21 & 67.35 & 68.13 & 59.29 & 50.64 & 60.54 & 63.53 & 73.77 & 55.22 & 49.65 \\
    \midrule
    \ReconBlock{(b) Implementation tool}{single-image input, GPT-6 Astra, Codex} \\
    \midrule
PyChrono & 56.83 & 4.71 & 26.9 & 54.43 & 65.10 & 65.53 & 25.53 & 64.46 & 51.51 & 59.23 & 49.17 & 57.89 & 32.56 & 97.29 \\
Three.js & 54.50 & 5.52 & 37.0 & 57.32 & 64.36 & 64.66 & 34.00 & 66.80 & 56.78 & 51.68 & 54.73 & 72.23 & 29.89 & 49.85 \\
CadQuery & 61.52 & 5.40 & 26.3 & 59.76 & 49.20 & 52.97 & 73.80 & 66.95 & 55.86 & 63.27 & 54.87 & 45.45 & 55.78 & 96.98 \\
Godot & 57.54 & 4.15 & 28.4 & 61.88 & 72.87 & 72.24 & 59.07 & 59.03 & 46.20 & 53.20 & 61.65 & 53.22 & 24.89 & 73.03 \\
Blender & \ReconBest{61.63} & 3.82 & 25.0 & 62.72 & 68.21 & 67.35 & 68.13 & 59.29 & 50.64 & 60.54 & 63.53 & 73.77 & 55.22 & 49.65 \\
    \midrule
    \ReconBlock{(c) Base model}{single-image input, Blender, Codex} \\
    \midrule
GPT-6 Luna & 52.40 & 2.62 & 22.2 & 32.68 & 39.93 & 47.04 & 47.73 & 14.17 & 14.54 & 72.12 & 78.55 & 74.70 & 44.22 & 91.02 \\
GPT-6.1 Sol & 60.49 & 4.40 & 41.2 & 59.96 & 56.93 & 56.36 & 68.73 & 64.28 & 53.52 & 61.02 & 55.10 & 64.53 & 54.44 & 70.00 \\
GPT-6 Astra & \ReconBest{61.63} & 3.82 & 25.0 & 62.72 & 68.21 & 67.35 & 68.13 & 59.29 & 50.64 & 60.54 & 63.53 & 73.77 & 55.22 & 49.65 \\
Qwen3.8 Max & 53.22 & 5.41 & --- & 41.28 & 39.51 & 40.55 & 33.00 & 54.82 & 38.52 & 65.15 & 59.01 & 59.70 & 41.89 & 100.00 \\
GLM-5.3 Flash & 28.04 & 4.60 & --- & 19.95 & 6.37 & 12.15 & 2.07 & 44.73 & 34.44 & 36.13 & 65.19 & 17.58 & 8.22 & 53.52 \\
Gemini 4 Argon & 53.33 & 4.21 & --- & 62.43 & 75.90 & 69.73 & 57.60 & 60.30 & 48.60 & 44.23 & 49.64 & 35.08 & 58.78 & 33.41 \\
DeepSeek V4.1 Flash & 60.98 & 14.75 & --- & 52.92 & 45.97 & 52.07 & 53.93 & 65.83 & 46.82 & 69.04 & 74.89 & 91.21 & 60.56 & 49.49 \\
    \midrule
    \ReconBlock{(d) Agent harness}{single-image input, GPT-6 Astra, Blender} \\
    \midrule
Codex & 61.63 & 3.82 & 25.0 & 62.72 & 68.21 & 67.35 & 68.13 & 59.29 & 50.64 & 60.54 & 63.53 & 73.77 & 55.22 & 49.65 \\
Codex Goal & 59.34 & 4.58 & 30.4 & 61.28 & 61.98 & 61.16 & 68.00 & 62.56 & 52.72 & 57.39 & 57.35 & 65.72 & 53.67 & 52.83 \\
Hermes & 62.44 & 2.58 & --- & 65.42 & 70.78 & 70.32 & 66.67 & 63.85 & 55.50 & 59.46 & 69.52 & 63.11 & 49.44 & 55.76 \\
OpenCode & 58.38 & 1.87 & 82.5 & 64.43 & 75.38 & 73.99 & 66.00 & 56.72 & 50.06 & 52.33 & 69.54 & 53.97 & 53.22 & 32.57 \\
PI & \ReconBest{65.34} & 1.60 & 46.3 & 70.49 & 71.16 & 71.62 & 77.93 & 72.46 & 59.28 & 60.19 & 0.00 & 84.43 & 80.44 & 75.90 \\
    \midrule
    \ReconBlock{(e) Method comparison}{single-image input} \\
    \midrule
VIGA & 47.40 & 0.14 & 13.3 & 29.49 & 20.83 & 28.41 & 17.00 & 56.76 & 24.47 & 65.30 & 74.68 & 69.10 & 39.44 & 77.96 \\
Resource2Skill & 59.78 & 1.21 & 20.0 & 45.68 & 50.47 & 57.07 & 45.53 & 60.60 & 14.73 & 73.87 & 65.42 & 74.95 & 57.11 & 98.01 \\
img2cad & 52.65 & 4.43 & 30.0 & 47.59 & 42.70 & 43.10 & 42.93 & 68.12 & 41.09 & 57.71 & 68.13 & 78.77 & 32.00 & 51.94 \\
Claude Fable 5.2 & 56.17 & 7.41 & 20.8 & 56.99 & 61.17 & 60.85 & 53.53 & 69.66 & 39.74 & 55.35 & 61.03 & 41.56 & 49.67 & 69.15 \\
GPT-6 Astra + Skill (Ours) & \ReconBest{69.99} & 4.70 & 40.5 & 67.90 & 69.25 & 70.82 & 69.20 & 70.24 & 59.98 & 72.08 & 71.67 & 95.45 & 55.56 & 65.64 \\
    \bottomrule
  \end{tabular}
  \par\endgroup

\vspace{5pt}
\end{minipage}
\par

\end{table*}

\begin{table*}[!t]
\centering
\captionsetup{skip=6pt}
\caption{\textbf{Ablations of review gates in long-horizon 3D decompilation and trajectory use in skill distillation.}
  GPT-6 Astra uses Codex and Blender for single-image modeling.
  Panel (a) tests the reference-alignment and 3D-quality reviews separately and together.
  Panel (b) compares skills distilled with and without trajectories, both using trial feedback.
  Both panels report $\Delta$Overall relative to the shared no-skill baseline (61.63 on all 30 cases) from Table~\ref{tab:reconstruction-results}(c). Each LOO gain compares both configurations on the same 29 remaining cases.}
  \label{tab:decompilation-ablations}
\begingroup
\fontsize{8.3}{9.7}\selectfont
\setlength{\tabcolsep}{0.85pt}\renewcommand{\arraystretch}{1.09}
\setlength{\aboverulesep}{0.7pt}\setlength{\belowrulesep}{0.7pt}
\begin{minipage}[t]{.49\textwidth}
\centering
\begin{tabular*}{\linewidth}[t]{@{\extracolsep{\fill}}lrrrrr@{}}
\toprule
\rowcolor{black!7}\multicolumn{6}{c}{\textit{(a) Long-horizon decompilation}} \\
\textbf{Configuration} & \textbf{Match}$\uparrow$ & \textbf{Quality}$\uparrow$ & \textbf{Overall}$\uparrow$ & $\Delta$\textbf{Overall} & \textbf{LOO range} \\
\midrule
Codex baseline                  & 62.72 & 60.54 & 61.63 & --- & --- \\
    Quality only          & 56.72 & \textbf{85.18} & 70.95 & +9.32 & [+6.41, +10.61] \\
    Alignment only & 61.11 & 73.12 & 67.12 & +5.49 & [+2.25, +8.08] \\
    Full harness                    & \textbf{71.53} & 79.24 & \textbf{75.39} & \textbf{+13.76} & [+10.43, +15.32] \\
\bottomrule
\end{tabular*}
\end{minipage}\hfill%
\begin{minipage}[t]{.49\textwidth}
\centering
\begin{tabular*}{\linewidth}[t]{@{\extracolsep{\fill}}lrrrrr@{}}
\toprule
\rowcolor{black!7}\multicolumn{6}{c}{\textit{(b) Trajectories in skill distillation}} \\
\textbf{Configuration} & \textbf{Match}$\uparrow$ & \textbf{Quality}$\uparrow$ & \textbf{Overall}$\uparrow$ & $\Delta$\textbf{Overall} & \textbf{LOO range} \\
\midrule
Without skill                     & 62.72 & 60.54 & 61.63 & --- & --- \\
    \raisebox{-.45\baselineskip}{\shortstack[l]{+ Skill\\(no trajectories)}} & 65.71 & 64.79 & 65.25 & +3.62 & [+0.29, +5.62] \\
    \raisebox{-.45\baselineskip}{\shortstack[l]{+ Skill\\(with trajectories)}}  & \textbf{67.90} & \textbf{72.08} & \textbf{69.99} & \textbf{+8.36} & [+4.99, +9.70] \\
\bottomrule
\end{tabular*}
\end{minipage}
\endgroup
\end{table*}

\begin{figure*}[!t]
  \centering
  \includegraphics[width=\textwidth]{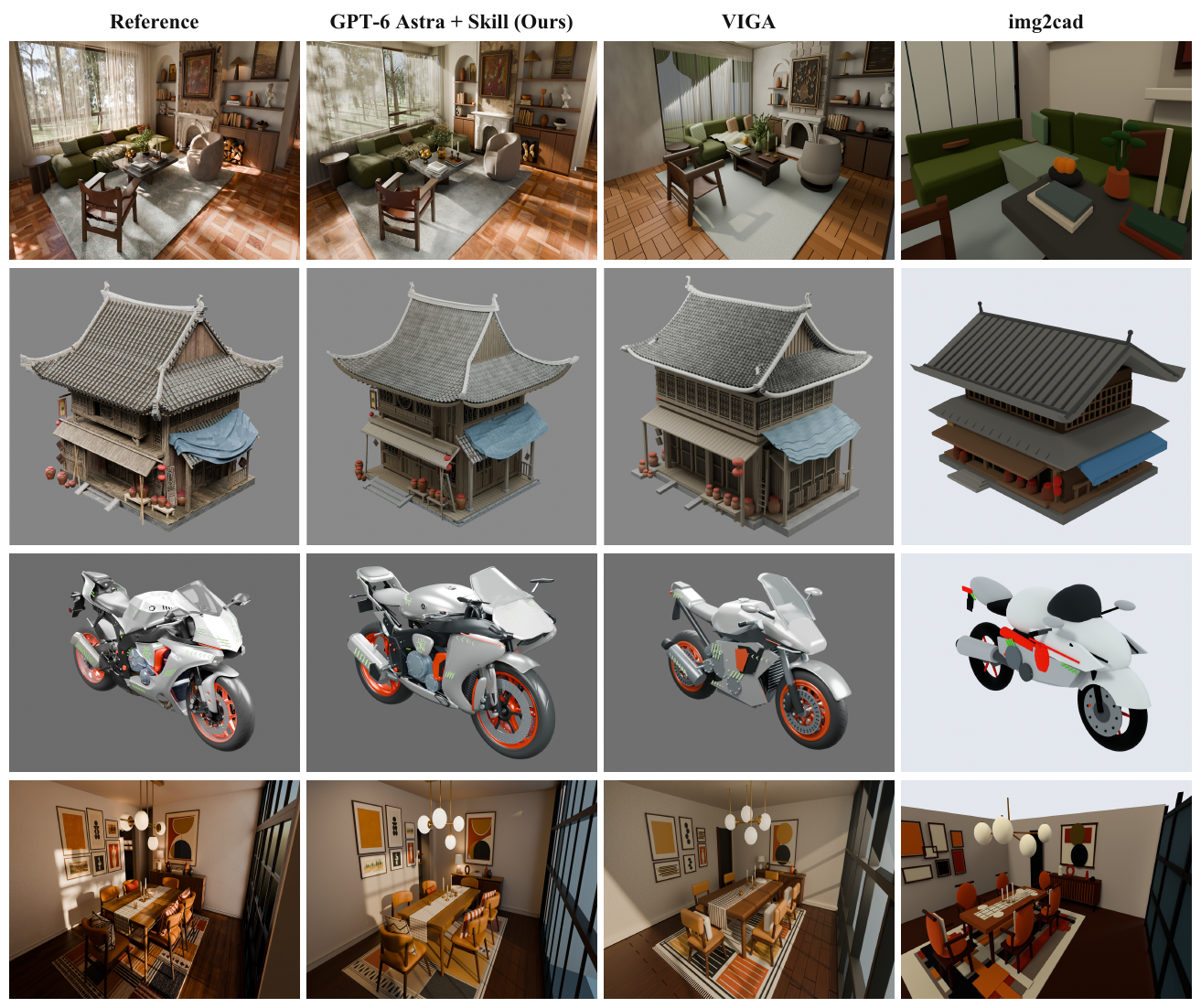}
  \captionsetup{skip=7pt}
  \caption{\textbf{Single-image 3D modeling across four targets.}
  Each row compares our GPT-6 Astra model with VIGA and img2cad from a viewpoint aligned with the reference image.
  In our living-room model, the sofa sits along the sunlit window, with the coffee table between the sofa and the armchair.
  In the dining room, warm light from the right falls across the table and the framed prints on the opposite wall.
  The building captures the upward sweep of the eaves at the roof corners, while the motorcycle retains its curved silver fairing and angled exhaust.}
  \label{fig:single-image-method-comparison}
  \vspace{-4pt}
\end{figure*}

\subsection{Distilled skills for single-image 3D modeling}

\paragraph{Qualitative results.}
Figure~\ref{fig:skill-multiview} shows differences in layout and lighting even from the reference
viewpoint. The baseline interiors contain fewer objects, follow the reference layout less closely,
and show less variation in light and shadow. With the distilled skill, cookware and dishes cluster
around the stove, seating surrounds the coffee table, and daylight casts shadows across the
cabinets and floor. Other views reveal differences in geometry. Both cars have a recognizable front
silhouette, but the baseline rear ends in a boxy panel while the skill-guided body curves around
the rear corners. In the bathroom, the baseline faucet appears to float above the counter, and the
basin surface is discontinuous. The skill-guided sink forms a continuous recessed bowl beneath the
faucet. These observations are consistent with the larger gain in Quality than in Match for GPT-6
Astra (Table~\ref{tab:skill-effect-common30}).

\begingroup
\makeatletter
\renewcommand{\paragraph}{\@startsection{paragraph}{4}{\z@}{6.5pt}{-1em}{\normalfont\normalsize\bfseries}}
\makeatother
\setlength{\parskip}{0pt}
\paragraph{Quantitative results.}
With the distilled skill, Overall scores in Table~\ref{tab:skill-effect-common30} exceed the no-skill
baselines by 8.36 points for GPT-6 Astra, 3.65 for DeepSeek V4.1 Flash, and 3.11 for Claude Opus 5.5.
All three agents gain more in Quality than in Match. GPT-6 Astra scores 11.54 points higher in Quality
and 5.18 higher in Match. For DeepSeek V4.1 Flash, Quality rises by 6.97 points, while Match changes from 43.02 to 43.36.
All three agents retain a positive Overall gain when any one of the 30 cases is omitted. The smallest gains are 4.99 points for GPT-6 Astra, 0.64 for DeepSeek V4.1 Flash, and 0.72 for Claude Opus 5.5.

\par\endgroup

\subsection{Benchmarking 3D modeling agents}

Among the reference modalities in Table~\ref{tab:reconstruction-results}, single images yield the highest Match (62.72), while native 3D inputs lead on both surface metrics and Quality (84.05).
Blender and CadQuery score 61.63 and 61.52 Overall, with Blender ahead on Match and CadQuery on Quality.
GPT-6 Astra leads the base models on Overall (61.63). In Table~\ref{tab:reconstruction-results}(d), PI leads on both Match (70.49) and Overall (65.34).
GPT-6 Astra with the distilled skill has the highest Overall score (69.99) among the single-image methods in Table~\ref{tab:reconstruction-results}(e).
Figure~\ref{fig:single-image-method-comparison} compares reference-view renders from GPT-6 Astra + Skill, VIGA, and img2cad on four evaluation cases.

Multiple views and video outperform single images on both surface metrics, yet score lower on Match (44.48 and 48.33 vs.\ 62.72).
With one image, the agent can refine object placement in the view used for scoring. Across views, it must also estimate camera poses and match objects.

\subsection{Ablation studies}

\begingroup
\makeatletter
\renewcommand{\paragraph}{\@startsection{paragraph}{4}{\z@}{6.5pt}{-1em}{\normalfont\normalsize\bfseries}}
\makeatother
\setlength{\parskip}{0pt}
\paragraph{Review gates in long-horizon 3D decompilation.}
Table~\ref{tab:decompilation-ablations}(a) shows how the two reviews affect the balance between reference fidelity and output quality.
The 3D-quality review alone yields the highest Quality score (85.18), but its Match score is 56.72.
Adding the reference-alignment review raises Match to 71.53, while Quality falls to 79.24.
The gain in Match lifts Overall to 75.39, compared with 70.95 for quality review alone and 67.12 for alignment review alone.
With both reviews, the smallest LOO gain over the shared baseline is 10.43 Overall points.

\paragraph{Long-horizon trajectories in skill distillation.}
Both conditions in Table~\ref{tab:decompilation-ablations}(b) use a budget of three rounds.
With one distillation run per condition, GPT-6 Astra scores 69.99 Overall with trajectories and trial feedback, compared with 65.25 with trial feedback alone.
Both distilled skills remain above the no-skill baseline after every omission. The smallest gain is 4.99 points with trajectories and 0.29 points with trial feedback alone.
Most of this additional benefit appears in the quality of the models the target agent produces: Quality improves by 7.29 points, while Match improves by 2.19.
\par\endgroup

\section{Conclusion}

Decompile to Learn distills checks and repairs from long-horizon 3D decompilation trajectories into reusable skills.
On 30 single-image modeling cases, GPT-6 Astra, DeepSeek V4.1 Flash, and Claude Opus 5.5 score higher in output quality and Overall with the distilled skill.

\paragraph{Limitations.}
When modeling moving objects and dynamic scenes, our long-horizon 3D decompilation agent tends to fit the motion observed in the reference. Inferring the underlying physics remains difficult, so the resulting 3D program may behave unrealistically when initial conditions or applied forces change.

\clearpage
\appendix
\setcounter{figure}{0}
\setcounter{table}{0}
\setcounter{equation}{0}
\renewcommand{\thefigure}{S\arabic{figure}}
\renewcommand{\thetable}{S\arabic{table}}
\renewcommand{\theHfigure}{supp.\arabic{figure}}
\renewcommand{\theHtable}{supp.\arabic{table}}
\renewcommand{\theHequation}{supp.\arabic{equation}}
\captionsetup{hypcap=false,justification=justified,singlelinecheck=false}
\urlstyle{tt}
\begingroup
\small
\sloppy
\setlength{\parskip}{0pt}
\section{Additional 3D Modeling Results}
\newcommand{\showcaseref}[1]{\hyperref[fig:#1]{\textcolor[rgb]{0.12,0.29,0.56}{Fig.~\ref*{fig:#1}}}}
\noindent We examine how a 3D modeling agent uses visual references to build individual objects, compose scenes, and model motion. Each task calls for a different kind of reasoning about geometry, from fitting parts together to coordinating the motion of objects in contact.

\paragraph{Scene modeling.}
Given an image or video, the agent can model the relative sizes and positions of objects and reproduce how light falls across a scene (\showcaseref{scenes}). In the dining room, chairs flank the long sides of the table. Sunlight from the right falls across the tabletop and illuminates the framed prints on the opposite wall.

\paragraph{Object modeling.}
The agent can build an object from parts at different scales while preserving how they connect (\showcaseref{objects}). In the bicycle modeled from a single image, thin spokes connect the hub to the rim. Their spacing preserves the open gaps that give the wheel its internal structure.

\paragraph{4D modeling.}
For dynamic scenes, the agent can encode changes in pose and shape over time in a 3D program (\showcaseref{motion}). Modeling an interaction also requires coordinating the motions of separate parts. In the box-folding sequence, the grippers move toward the flaps as the flaps rotate closed. Reproducing the observed action depends on where the grippers meet the cardboard and when that contact occurs.

\paragraph{Comparison on shared references.}
\showcaseref{modalities} compares five agent configurations on the same cabin image, box-folding video, and native 3D car scene. The three GPT-6 Astra configurations capture the broad scene layouts, with the clearest differences in local geometry and materials. Our models preserve the individual porch steps and place the gripper tips against the cardboard flap in the video frame. On the car, our model reproduces the tree reflections visible in the reference windshield. The glass appears nearly uniform in the Codex and Codex Goal outputs.

\section{From Long-Horizon Trajectories to Modeling Skills}
\noindent Long-horizon 3D decompilation records how a modeling agent builds, checks, and repairs a 3D program. The distillation agent uses these trajectories from seven training cases to propose reusable modeling instructions. We refine the instructions over three \emph{distillation rounds}.

\paragraph{What happens in one round.}
The distillation agent proposes three candidate skills. For each candidate, the trial student builds fresh models from the same seven images. An independent reviewer compares the anonymized outputs with the native 3D reference for each case and ranks them by fidelity. The candidate with the most points across cases wins the round. Its instructions and the trial feedback guide the next round of proposals.

\paragraph{Models built with successive skills.}
\showcaseref{skill-rounds} shows separate modeling runs on training scenes, using the skill selected in each round. The first review found empty shelves in the store model. The second selected skill asked the agent to complete one prototype, including its visible contents, before making copies. The resulting store model includes bottles on the shelves. With the third skill, the bottles occupy open bays of different sizes, as in the reference.

\paragraph{The final modeling skill.}
\showcaseref{complete-skill} gives the skill selected in the third round. It retains the earlier instructions on spacing and complete prototypes and adds checks on shape and pose. For a hinged part, the agent reproduces the pose shown in the reference and places the hinge and supports in a shared local coordinate system so they stay connected.

\section{Experimental Details and Reproducibility}
\newcommand{\protocolref}[2]{\hyperref[#1]{\textcolor[rgb]{0.12,0.29,0.56}{#2~\ref*{#1}}}}
\subsection{Agent configurations and per-case measurements}
\noindent In Table~1 of the main paper, all three target agents use the same frozen skill. Each agent models the same 30 images with and without it, using the same model, harness, and Blender setup. These cases are disjoint from the seven training and three validation cases. \protocolref{tab:supp-effort}{Supplementary Table} gives the settings used to generate the trajectories and distill the skill. The three validation references are kitchen reference images, used only for a final no-skill versus selected-skill comparison under a 10-hour budget.

\par\smallskip\noindent
\begin{minipage}{\linewidth}
\captionof{table}{\textbf{Harness and reasoning effort for long-horizon 3D decompilation and skill distillation.} All roles use GPT-6.1 Sol.}
\label{tab:supp-effort}
\small
\renewcommand{\arraystretch}{1.08}
\begin{tabular*}{\linewidth}{@{}l@{\extracolsep{\fill}}lll@{}}
\toprule
Experimental stage & Agent role & Harness & Effort\\
\midrule
Long-horizon 3D decompilation & Modeler & PI & \texttt{high}\\
 & Reference and 3D-quality reviewers & PI & \texttt{max}\\
\addlinespace[2pt]
Skill distillation with trajectories & Distillation agent & Codex & \texttt{high}\\
Feedback-only skill distillation & Distillation agent & Codex & \texttt{high}\\
\bottomrule
\end{tabular*}
\end{minipage}\par

\paragraph{Selecting a skill.}
Each condition in the main paper's Table~3(b) ran once for three rounds. In each round, the trial student tested three candidate skills on the same seven training cases. A blind reviewer ranked their available outputs, the no-skill baseline, and the long-horizon output against each native 3D reference. A candidate earned one point for each output it outranked; ranking second among five gives three points. Ties were broken by fewer artifact failures, then candidate order. The highest total across cases won the round.

\paragraph{Image measurements.}
MS-SSIM and LPIPS (AlexNet) compare the candidate and reference images. MUSIQ (KonIQ) and NIMA (AVA) score the candidate render alone. NIMA reports $\sum_{k=1}^{10} k\,p_k$, where $p_k$ is the predicted probability of $k$ stars. GPT-M rates reference agreement and GPT-R rates render quality, both on a 0--100 scale. For single-image scoring in the main paper's Tables~1 and~3, GPT-6.1 Sol uses \texttt{medium} effort. Its GPT-M rubric weights shape and layout (40\%), distinctive structure (40\%), and material and color (20\%).

\paragraph{Geometry measurements.}
Our standard protocol aligns the models on 8,192 sampled surface points and scores them on 50,000 new points. Let $P,R$ denote the aligned candidate and reference samples and $D$ the reference bounding-box diagonal. With $d(x,Y)=\min_{y\in Y}\lVert x-y\rVert_2$, we report Chamfer distance as a percentage of $D$,
\begin{equation}
  \mathrm{CD}=\frac{50}{D}\left(\frac{1}{|P|}\sum_{p\in P}d(p,R)
                        +\frac{1}{|R|}\sum_{r\in R}d(r,P)\right).
\end{equation}
Surface precision $p$ is the fraction of candidate points within $0.01D$ of the reference, and recall $r$ is the reverse fraction. The surface F-score is $F_1=2pr/(p+r)$, or zero if $p+r=0$. For mesh validity, $E$ counts edges shared by at least two faces and $B$ counts those shared by more than two faces or traversed in the same direction by exactly two. The invalid interior-edge rate is $\mathrm{IE}=100B/E$ percent when $E>0$.

\subsection{From per-case measurements to reported scores}
\noindent Each row in Tables~1--3 of the main paper summarizes one configuration. We first average each raw measurement across eligible cases, then map those averages to a common scale. This procedure gives the five Match components and four Quality components in \protocolref{tab:score-bounds}{Supplementary Table}.

\paragraph{Eligible cases.}
Let $S$ be the evaluation cases in a comparison. For group $g$ (Match or Quality), $S_g$ includes the cases with valid values for every component of $g$. With raw measurement $x_{ij}$ for case $i$ and component $j$, the group uses
\begin{equation}
  \bar{x}_j(S)=\frac{1}{|S_g|}\sum_{i\in S_g}\tilde{x}_{ij},
  \qquad
  \tilde{x}_{ij}=
  \begin{cases}
    \min(x_{ij},1.0), & j=\mathrm{IE},\\
    x_{ij}, & \text{otherwise}.
  \end{cases}
\end{equation}
The per-case cap for IE is one percentage point. For PyChrono, four models have no eligible interior edges, so 30 cases contribute to Match and 26 to Quality.

\paragraph{Normalization.}
The bounds $L_j,U_j$ in \protocolref{tab:score-bounds}{Supplementary Table} are fixed across configurations and leave-one-case-out comparisons. The bounds are the observed extrema of the main-table rows, rounded outward, and are held fixed for all comparisons. Write $t_j=(\bar{x}_j(S)-L_j)/(U_j-L_j)$, let $c(t)=\min(1,\max(0,t))$, and let $\rho$ round half up to two decimal places. The normalized score is
\begin{equation}
  \label{eq:sup-normalization}
  z_j(S)=
  \begin{cases}
   \rho\!\left(100\,c(t_j)\right),
       & \text{higher is better},\\[2pt]
   \rho\!\left(100\,c(1-t_j)\right),
       & \text{lower is better}.
  \end{cases}
\end{equation}
\begin{center}
\begin{minipage}{\linewidth}
\captionof{table}{\textbf{Fixed calibration bounds for the nine raw metric means.} Arrows indicate the preferred direction. CD and IE use percentage points. MS-SSIM and $F_1$ use ratios.}
\label{tab:score-bounds}
\centering
\renewcommand{\arraystretch}{1.18}
\begin{tabular*}{\linewidth}{@{}l@{\extracolsep{\fill}}lrr@{}}
\toprule
Group & Metric & Lower bound $L_j$ & Upper bound $U_j$\\
\midrule
Match & MS-SSIM $\uparrow$ & 0.45 & 0.85\\
      & LPIPS $\downarrow$ & 0.05 & 0.50\\
      & GPT-M $\uparrow$ & 50 & 100\\
      & CD $\downarrow$ & 1.25 & 3.50\\
      & $F_1$@1\% $\uparrow$ & 0.25 & 0.65\\
\midrule
Quality & MUSIQ $\uparrow$ & 68 & 76\\
        & NIMA $\uparrow$ & 5.1 & 5.6\\
        & GPT-R $\uparrow$ & 65 & 95\\
        & IE $\downarrow$ & 0 & 0.16\\
\bottomrule
\end{tabular*}
\end{minipage}
\end{center}

\paragraph{Match, Quality, and Overall.}
Let $\mathcal M$ and $\mathcal Q$ denote the five Match and four Quality components. Each component has equal weight within its group, and the two groups contribute equally to Overall,
\begin{equation}
 \label{eq:sup-overall}
 \begin{gathered}
 M=\rho\!\left(\frac{1}{5}\sum_{j\in\mathcal M}z_j(S)\right),\qquad
 Q=\rho\!\left(\frac{1}{4}\sum_{j\in\mathcal Q}z_j(S)\right),\\[3pt]
 O=\rho\!\left(\frac{M+Q}{2}\right).
 \end{gathered}
\end{equation}
For GPT-6 Astra with the skill, the raw GPT-M mean is $84.60$. With bounds $[50,100]$, \protocolref{eq:sup-normalization}{Eq.} gives \mbox{$2(84.60-50)=69.20$}. Using all nine normalized components, \protocolref{eq:sup-overall}{Eq.} gives Match $67.90$, Quality $72.08$, and Overall $69.99$.

\paragraph{Overall gain and leave-one-case-out range.}
For a configuration $a$, its baseline $b$, and the full set $S$ of 30 cases, let $\Delta(S)=O_a(S)-O_b(S)$.
We omit each case $i$ from both configurations, recompute their scores on the remaining 29 cases, and report
\begin{equation}
 \begin{gathered}
 \Delta_{-i}=\Delta(S\setminus\{i\}),\\[3pt]
 \mathrm{LOO\ range}=\left[\min_{i\in S}\Delta_{-i},\;\max_{i\in S}\Delta_{-i}\right].
 \end{gathered}
\end{equation}
For the same Astra comparison, the full-set gain is $69.99-61.63=8.36$ points. Omitting one case at a time gives gains from $4.99$ to $9.70$ points.

\clearpage
\plate{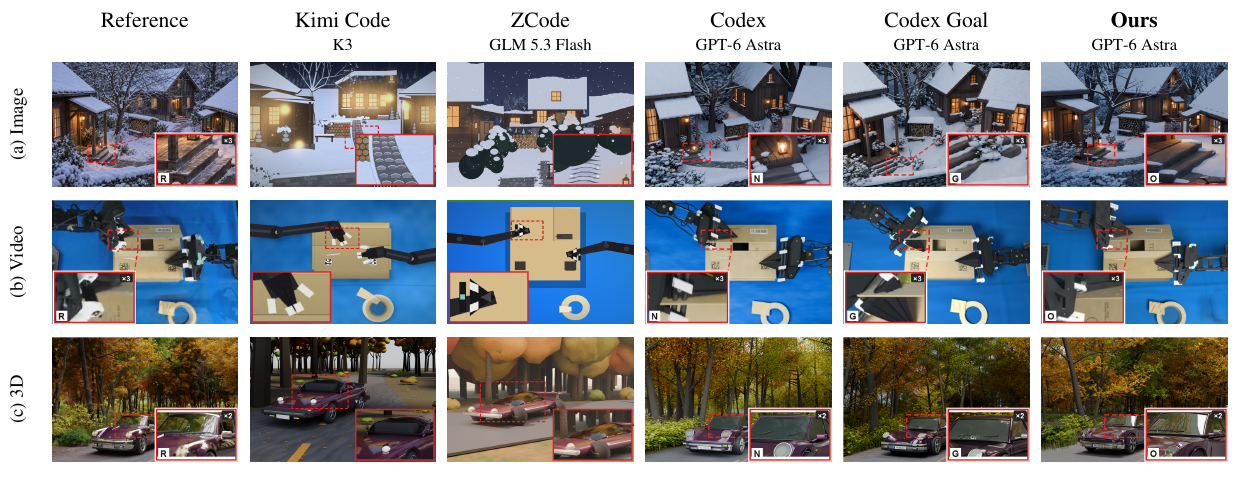}{\textheight}
  {\textbf{Qualitative decompilation comparison.} Rows show image, video, and existing-3D-model references; columns show the reference, Kimi Code (K3), ZCode (GLM 5.3 Flash), Codex, Codex Goal, and Ours. The three Codex columns use GPT-6 Astra. Insets enlarge the porch, gripper--box contact, and windshield regions. In our cabin model, steps lead from the snowy path to the lit porch. The box-folding frame shows the gripper tips against the cardboard flap, and the car's windshield reflects the surrounding trees.}
  {fig:modalities}

\plate{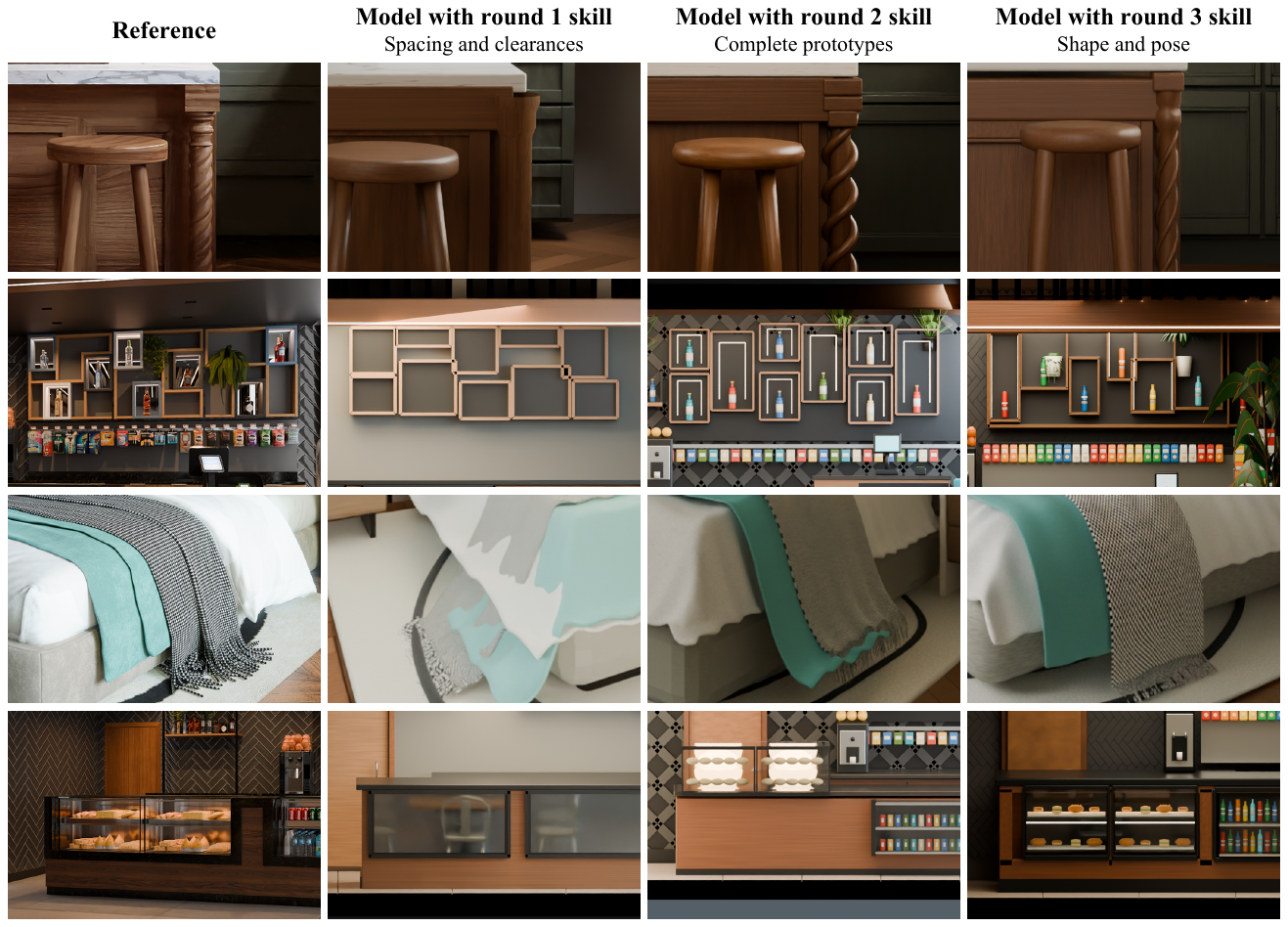}{0.53\textheight}
  {\textbf{Models built with successive skills.} Each output comes from a fresh run with that round's selected skill. The headings identify the new instructions. With the third skill, the bed runner hangs past the coverlet and the bakery goods sit behind glass beneath the counter, as in the references.}
  {fig:skill-rounds}

\clearpage
\plate{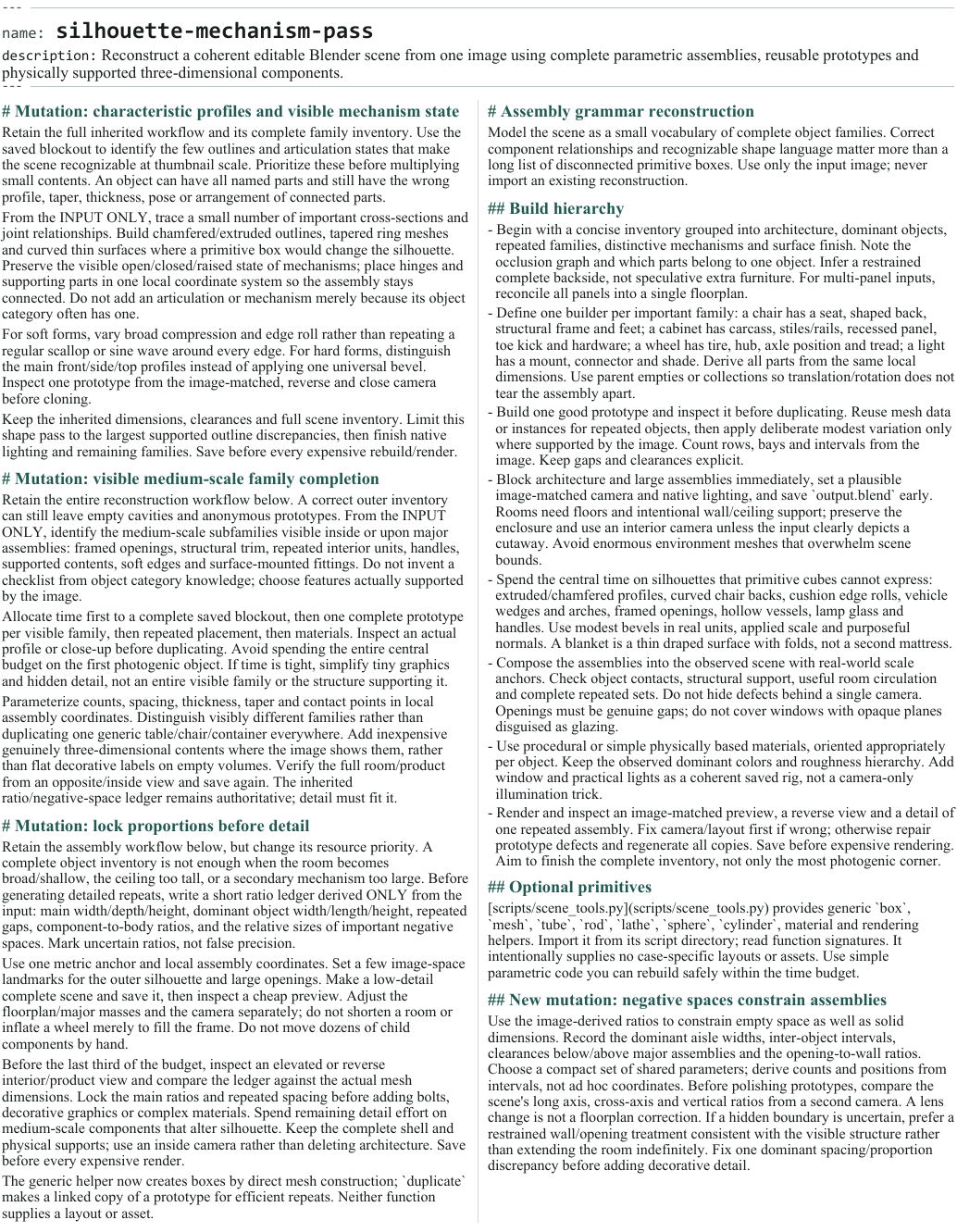}{0.94\textheight}
  {\textbf{The complete distilled modeling skill.} The agent checks proportions and gaps against the reference image to guide object size and placement. Inspecting a prototype from several views helps the agent catch missing supports or shape errors before making copies.}
  {fig:complete-skill}

\endgroup
\end{document}